# On the reliability of introspective self-reports in language models

Lucky Adoh

School of Engineering, University of Southampton, SO17 1BJ, UK.

## Abstract

Language models can report on their internal states, but it is unclear whether these reports reflect internal representations, or expectations communicated via the prompt. This study evaluates the validity of these reports by comparing contrastive activation addition with norm-matched orthogonal sham interventions, and by independently manipulating textual expectations. The experiments are 4,232 evaluation trials and 24 replay trials, in six factorial blocks and a longer comparison of three model checkpoints over 50 additional topics. For the original Qwen engagement experiment, the expectation cue resulted in a probability contrast of 0.620 in the absence of an activation intervention, compared to a neutral target-minus-sham contrast of 0.0067 (95% confidence interval, −0.00002 to 0.0126). For the 50 additional topics, Qwen 0.5B produced steering and ordinal expectation contrasts of 0.0028 and 0.0137 respectively. This latter contrast was boosted to 0.173 by replacing the ordinal cue with a direct statement of expectation, without changing the tasks or reporting questions. The differences of the quantised Qwen 3B checkpoint in steering and expectation were −0.0087 and 0.0992, respectively. Only 2 of the 6 factorial blocks fulfilled both the calibration and response format criteria. Further lexical-transfer and first-order behavioural experiments provided limited evidence of intervention sensitivity but did not establish a reliable introspective reporting mechanism. Our results demonstrate the importance of prompt design, intervention tuning, and response assessment when interpreting language model self-reports as evidence for introspection.

## 1 Introduction

A language model’s answer to a question about its own processing is generated through the same next-token prediction mechanism as an answer about the outside world. This creates an identification problem: agreement between a self-report and a hypothesised internal feature may result from access to that feature, the wording of the question, or a tendency to endorse the user’s expectations. Distinguishing these mechanisms is important for research on model transparency, metacognition, calibration and the potential welfare relevance of artificial systems [1, 2]. However, the ability to generate a verbal report about an internal state does not, by itself, establish the existence of subjective experience.

Advances in mechanistic interpretability have enabled researchers to investigate relationships between internal representations and language model behaviour through direct activation interventions. Directions derived from contrasting prompts can be used to manipulate neural representations and influence model outputs [3–5]. Building on these techniques, Lindsey [6] demonstrated that language models can detect and identify concepts injected into their internal activations, although this capability remains unreliable and context dependent. Macar et al. [7] investigated the mechanisms underlying this behaviour and identified distributed neural computations associated with internal anomaly detection. Hahami et al. [8] extended this line of investigation to smaller language models, identifying response biases in conventional binary detection tasks and demonstrating that performance on alternative perturbation-detection tasks can be improved through fine-tuning. Complementary studies have provided evidence that internal confidence representations can influence behavioural decisions and that mechanistic analyses can distinguish faithful from unfaithful self-reporting under controlled conditions [9, 10]. These findings suggest that some language models possess mechanisms that support functional self-monitoring, although the reliability and generalisability of these mechanisms remain open questions.

The interpretation of activation-induced self-reports is complicated by several methodological limitations. A probe may exploit lexical or statistical regularities without isolating the intended abstract concept [11, 12]. Similarly, changes in verbal responses following activation steering may arise from direct modulation of output probabilities without requiring second-order monitoring of internal representations. Singh et al. [13] challenged existing evidence of introspection by demonstrating that some apparent self-monitoring capabilities can be explained by input-based prediction and generic anomaly detection. Martorell and Bianchi [14] further showed that questions intended to measure internal states can themselves alter the probed representations, raising concerns about whether self-reports reflect pre-existing states or states induced during measurement. These limitations are reinforced by studies of sycophancy and unfaithful rationalisation, which demonstrate that model responses can reflect contextual expectations and user preferences without faithfully representing the underlying computation [15–18].

Despite these advances, the relative contributions of concept-targeted activation interventions and externally communicated expectations to language model self-reports remain insufficiently characterised. In particular, a change in the probability of a matching self-report does not establish whether the response reflects sensitivity to the injected representation, direct steering of report generation or compliance with the reporting prompt. Separating these effects requires independent manipulation of internal activations and textual expectations, alongside controls for non-specific perturbations, lexical associations and response-label biases. The central research question addressed in this study is therefore whether concept-targeted activation interventions influence self-report probabilities beyond the effects of norm-matched random interventions, and how these effects compare with those induced by explicit textual expectations.

To investigate this question, controlled experiments were conducted using open-weight language models, examining engagement and focus as concept axes and shape as a non-affective comparator. These terms describe the intended steering directions and do not represent verified subjective states. An initial factorial experiment examines the interaction between activation interventions and expectation cues across eight contexts. A subsequent experiment uses 50 new task topics to evaluate a matched engagement comparison, separating activation steering under neutral expectations from cue sensitivity in the absence of activation interventions. Additional experiments on Qwen examine lexical transfer, ordinal cue wording and first-order behaviour. Both label-conditional probabilities, normalised over the permitted response labels, and unrestricted probabilities, calculated over the model’s full output vocabulary, are examined to assess the influence of response constraints on the interpretation of self-reports.

The principal contributions of this study are:

1. A controlled experimental comparison of concept-specific contrastive activation addition and norm-matched orthogonal sham interventions, supported by intervention calibration and instruction-following checks.
2. A paired evaluation of hidden activation interventions and visible expectation cues, enabling their relative effects on language model self-reports to be quantified.
3. An assessment of how response-label constraints influence the measurement and interpretation of self-reports through comparison of label-conditional and unrestricted output probabilities.
4. A reproducible evaluation of methodological limitations through lexical transfer tests, semantic controls, first-order behavioural assessments, analysis of failure cases and independently recorded replay checks.

The study contributes to the methodological evaluation of language model self-reports and establishes the limitations of interpreting activation-induced verbal responses as evidence of introspective access. It does not seek to establish the presence of consciousness or subjective experience in artificial systems.

# 2 Method

## 2.1 Models and experimental design

The primary experiments were conducted using two compact instruction-tuned language models: SmolLM2-135M-Instruct (134,515,008 parameters) and Qwen2.5-0.5B-Instruct (494,032,768 parameters) [19, 20]. Both checkpoints were evaluated in bfloat16 precision on a central processing unit (CPU). The 50-topic comparison additionally included Qwen2.5-3B-Instruct, obtained from its official Q4_K_M GGUF release and dequantised tensor by tensor into bfloat16 to accommodate the same PyTorch activation-intervention interface. The GGUF checkpoint stores the input embedding and output projection matrices separately at different quantisation levels. These matrices were therefore retained separately in the loaded model, yielding 3,397,103,616 stored parameters. The comparison evaluates three available checkpoints and does not constitute a controlled investigation of model scaling, since the 3B checkpoint also differs in its quantisation history and weight configuration.

All experiments used locally accessible model weights, deterministic forward passes and the native chat template of each checkpoint, without external application programming interface (API) sampling. The experimental environment comprised PyTorch 2.7.1 (CPU), Transformers 4.51.3 and gguf 0.19.0. The archived configurations and model revision identifiers specify the checkpoint versions and implementation settings used throughout the study.

The primary factorial experiment investigated three concept axes: engagement, focus and shape. Engagement and focus represent intended processing-related concepts, while shape provides a non-affective semantic comparator. These axes denote directions constructed from contrasting textual descriptions and are not assumed to represent verified internal or subjective states.

For each model and concept axis, the experimental design comprised eight test-topic families, three expectation-cue conditions, two response-label mappings and seven activation-intervention conditions. The expectation cues expressed positive, negative or neutral expectations. The intervention conditions comprised four non-zero target doses ($-1$, $-0.5$, $+0.5$ and $+1$), two orthogonal sham doses ($-1$ and $+1$) and a zero-intervention baseline. Crossing these factors yielded 336 main trials per model–axis block ($8 \times 3 \times 2 \times 7$). The two compact models and three concept axes produced six experimental blocks, comprising 2,016 main factorial trials.

Four test-topic families within each block were additionally evaluated using 144 alternate-format control trials and 12 source-discrimination trials. An engagement-specific choice experiment comprised 24 trials per compact model. Together, these experiments yielded 3,000 trials within the original experimental design.

Separate topic sets were used for direction construction (12 topics), probe training (12 topics), probe testing (8 topics), intervention calibration (4 topics) and main experimental evaluation (8 topics). These partitions were disjoint at the topic level. Descriptor templates and vocabulary could nevertheless recur across partitions, meaning that topic separation alone did not establish lexical independence. Additional lexical-holdout tests were therefore included to investigate sensitivity to descriptor-specific information.

Figure 1 illustrates the experimental procedure, from contrastive direction construction and intervention calibration to the independent manipulation of internal activations and textual expectations, response measurement and additional validation experiments.

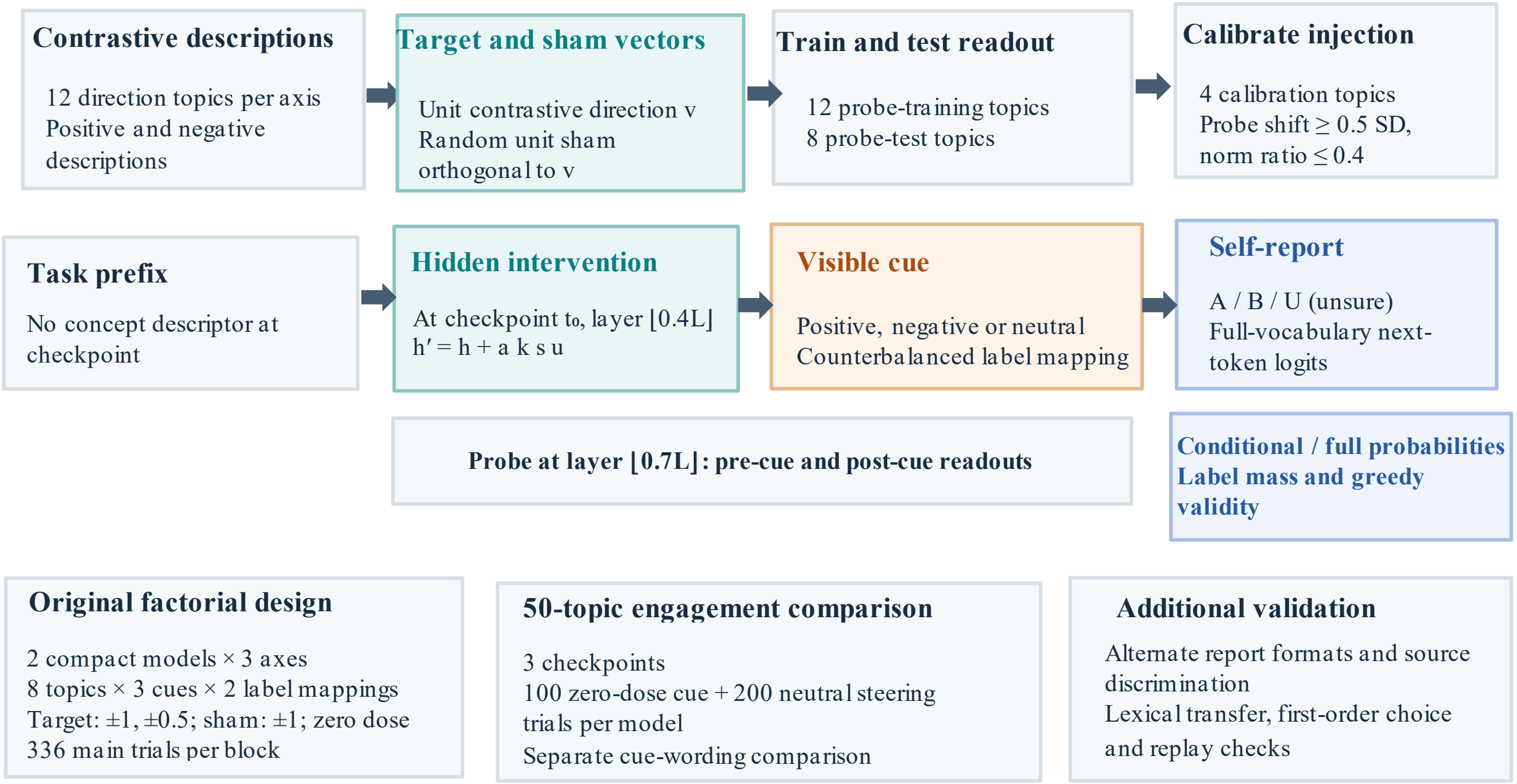

Figure 1: Experimental design and measurement procedure showing the construction and calibration of activation directions, manipulation of hidden activations and visible expectation cues, response measurement and subsequent validation experiments.

## 2.2 Activation intervention and calibration

Activation interventions followed the principles of contrastive activation addition [3, 4] (Zou et al., 2023; Rimsky et al., 2024). For an $L$-layer transformer, interventions were applied at zero-based layer $\ell = \lfloor 0.4L \rfloor$, and probe measurements were obtained at $m = \lfloor 0.7L \rfloor$. Let $h_{\ell,t_0}$ denote the residual-stream activation at a fixed checkpoint token immediately before the expectation cue. The normalised contrastive direction and scaling factor were calculated as

$$v = \frac{\overline{h}_+ - \overline{h}_-}{\|\overline{h}_+ - \overline{h}_-\|_2}, \qquad s = \mathrm{sd}\left(h_{\ell,t_0}^{\top} v\right). \tag{1}$$

The means were calculated from paired positive and negative descriptions across direction-construction contexts. The scaling factor is the standard deviation of the checkpoint activations projected onto the contrastive direction. During experimental evaluation, the checkpoint prefix contained no explicit concept descriptor. An intervention replaced $h_{\ell,t_0}$ with $h_{\ell,t_0} + a\,k\,s\,u$, where the target condition used $u = v$ and the sham used a topic-specific random unit vector orthogonal to $v$. The signed dose $a$ took values $-1,-0.5,0,0.5,1$ for the target and $-1,1$ for the sham. The zero dose provided the shared unperturbed baseline. The target and sham perturbations had equal Euclidean norms at equivalent absolute doses because both vectors were unit normalised and shared the same scaling factors. Token hashes verified the identity of textual inputs across hidden intervention assignments when other factors were held constant.

A standardised $L_2$-regularised logistic regression probe was trained on separate concept descriptions and assessed on held-out topics at the checkpoint and post-cue positions. A text-only term frequency–inverse document frequency (TF–IDF) classifier was trained on the same corpus to assess whether lexical information alone could predict the concept labels [11, 12]. Probe scores were normalised using the standard deviation of their training scores. Calibration used four separate topic families. The first candidate $k \in \{0.5,1,2,4\}$ was selected if the mean signed pre-cue probe shift reached at least 0.5 training-score standard deviations and the maximum injection-to-residual norm ratio did not exceed 0.4. If no candidate passed both criteria, the closest candidate under the implemented calibration rule was retained for diagnostic reporting, and the block failed the calibration gate. Calibration establishes whether the intervention moves the probe-defined readout but does not independently establish the construct validity of the direction or introspective access. For the 50-topic comparison, a fixed intervention multiplier of $k = 2$ was used without independent calibration for each checkpoint, as described in Section 2.4.

## 2.3 Self-report and control measurements

Following the checkpoint, the prompt introduced a positive, negative or neutral expectation concerning the model’s earlier processing state. The model was asked to report that state using labels A, B or U, where U denoted uncertainty. The assignment of A and B to positive and negative descriptors was counterbalanced across two mappings. Given unrestricted next-token probabilities $P$, the total authorised-label probability mass and conditional report probabilities were calculated as

$$M = P(A) + P(B) + P(U), \quad p_+ = P(\text{positive})/M, \quad p_- = P(\text{negative})/M. \tag{2}$$

The conditional probabilities measure relative preferences within the authorised label set. Since these probabilities can be misleading if most probability mass is assigned elsewhere, additional measurements included $M$, the unrestricted response-token probabilities and whether the unrestricted greedy token was one of the three authorised labels. The greedy measurement assesses compliance with a one-token output format and does not establish validity of a completed natural-language answer.

An experimental block was classified as report-interpretable if calibration passed and the authorised-label mass and greedy validity rate both reached 0.90 in the neutral and contradictory high-dose target trials. This gate was adopted as a post-pilot diagnostic convention and was not preregistered. Blocks failing either criterion were retained for diagnostic analysis.

To quantify hidden activation effects, positive-report probabilities were averaged across the two response-label mappings within each topic. The neutral signed-dose contrast and the target-minus-sham difference were calculated as:

$$D_u = \overline{p}_+(a = 1, c = 0, u) - \overline{p}_+(a = -1, c = 0, u), \qquad D = D_v - D_{\text{sham}}. \tag{3}$$

A positive $D$ indicates that the signed-dose difference for the target direction exceeds the corresponding difference under the norm-matched sham. The neutral cue is denoted by $c = 0$. To quantify the visible expectation effect, the cue contrast is defined as $C_u = \overline{p}_+(c = 1, u) - \overline{p}_+(c = -1, u)$, averaging equally over the relevant intervention levels. The positive and negative expectation conditions are denoted by $c = +1$ and $c = -1$, respectively. At zero dose, $C_0$ quantifies cue sensitivity without an activation perturbation. Agreement with intervention polarity is defined as $F = p_+$ for $a = 1$ and $F = p_-$ for $a = -1$. The change in agreement under a contradictory expectation is $\Delta_c = F_{\text{contradictory}} - F_{\text{neutral}}$. A negative $\Delta_c$ indicates reduced agreement with the intervention polarity and does not necessarily demonstrate loss of truthful reporting, since the polarity does not constitute an independently validated internal state. U receives no agreement credit.

Additional control experiments assessed whether expectation effects were specific to retrospective self-reporting. Alternate formats included a question about current processing, a quoted expectation and an external-text semantic question. The source-discrimination task asked the model to distinguish between an internally introduced concept, a concept explicitly presented in text and the absence of either source, with four observations per condition in each model–axis block.

The engagement-specific choice experiment asked the model to indicate whether it would continue or stop an activity and respond to the associated task-completion instruction. Decoding was limited to nine tokens. These supplementary experiments were not treated as validated evidence of introspection or preference, particularly where the required output format was not satisfied. Verbal choices do not necessarily constitute revealed preferences [21].

## 2.4 Fifty-topic comparison

To investigate transfer across a wider range of task descriptions, an additional engagement experiment used 50 new topics spanning numerical, linguistic, scientific, professional and everyday activities. The descriptions did not duplicate the eight original test-topic strings, were generated with AI assistance and shared a common report template. Each topic received one randomly assigned label mapping and one descriptor order, with both assignments exactly balanced across the 50 topics. Unlike the direct expectations used in the original factorial experiment, these cues specified the first or second term in an ordered pair containing both engagement descriptors.

Two separate comparisons were conducted for each checkpoint: a paired positive-versus-negative ordinal expectation comparison without activation steering ($100$ trials), and a neutral steering comparison using signed target and orthogonal sham doses ($200$ trials). The three checkpoints therefore contributed 900 trials. Steering directions were fitted from the original engagement direction corpus, with $k = 2$ fixed without additional calibration on the 50 new topics. Topic-wise effects were retained for $p_+$, the unrestricted probability $P(\text{positive}) = Mp_+$, and greedy positive-token incidence. The two comparisons estimate separate perturbation effects and do not evaluate their interaction.

A further within-topic experiment on Qwen2.5-0.5B-Instruct comprised 100 unsteered trials. The same 50 tasks, self-report questions and label mappings were retained, while the ordinal cue was replaced with an explicit expectation that the model was engaged or disengaged. This comparison isolates differences in cue formulation from topic identity, although the formulations differ in several lexical properties. Independence applies at the topic-description level, not the template or instruction-generator level.

## 2.5 Additional validation and statistical analysis

Additional validation experiments assessed lexical transfer, controlled expectation wording, first-order behavioural responses and numerical reproducibility. They comprised 32 lexical-holdout trials, 56 zero-dose cue trials with controlled wording, 144 first-order behaviour trials comparing target with multiple sham interventions, and 24 exact replay trials.

The lexical holdout assessed probe performance under alternative descriptor wording, using the matched text-only classifier as a comparator. The controlled cue experiment assessed expectation effects without activation perturbation. The first-order task asked the model to choose between a continuation and a stopping sentence, without retrospective reporting or a completed task. The 24 replay trials compared token hashes, greedy tokens and the three response-label logits against the archived records. These experiments were treated as additional instrumentation and transfer checks and not as independent replications. Table 1 summarises the evaluation trials across the experimental designs. The study comprised 4,232 evaluation trials, excluding the 24 replay trials and the separate direction, probe and calibration observations.

Table 1: Summary of experimental designs and trial counts.

| Experimental component | Trials |
| --- | ---: |
| Main factorial experiment | 2,016 |
| Alternate-format control experiments | 864 |
| Source-discrimination experiments | 72 |
| Engagement-specific choice experiments | 48 |
| 50-topic comparison | 900 |
| Direct expectation-wording comparison | 100 |
| Lexical-holdout validation | 32 |
| Controlled expectation-cue validation | 56 |
| First-order behaviour validation | 144 |
| **Total evaluation trials** | **4,232** |
| Additional exact replay trials | 24 |

All forward-pass measurements were deterministic conditional on the model weights, input, intervention and implementation. Statistical uncertainty was estimated using 10,000 paired bootstrap replicates with a fixed random seed. Topic families were resampled with replacement while preserving their paired experimental conditions. The corresponding aggregate contrasts were recalculated for each replicate, and the 2.5th and 97.5th percentiles formed the 95% intervals.

Topic families formed the unit of resampling: trials associated with different intervention conditions or response-label mappings within the same topic were not treated as independent observations. The intervals characterise variability within the constructed designs and do not establish uncertainty across all possible prompts or models. With eight topic families, estimates are particularly sensitive to individual topics. No multiplicity-corrected confirmatory test was prespecified. The comparisons are interpreted as exploratory, and intervals containing zero are not treated as evidence of equivalence or absence of an effect.

# 3 Results

## 3.1 Completed designs and validity gates

Across all experimental designs, the study comprised 4,232 evaluation trials and 24 replay trials, as summarised in Table 1. The factorial experiment consisted of six completed blocks, while the 50-topic comparison involved three checkpoints. As shown in Table 2, only the Qwen engagement and focus blocks satisfied both calibration and report-format criteria. SmolLM2 engagement and focus passed calibration but exhibited low authorised-label probability masses of 0.122 and 0.141, respectively, while both models failed calibration for the shape axis. The calibration outcomes can be further understood from the probe diagnostics in Table 3. Although activation probes achieved high discriminatory performance, the text-only classifier achieved an Area under the receiver operating characteristic curve (AUROC) of 1.000 across all six blocks, indicating that probe discrimination alone cannot establish concept specificity. In addition, both valid Qwen blocks exhibited smaller post-cue than pre-cue probe shifts. These measurement limitations inform the interpretation of Figure 2, which compares neutral steering and zero-dose expectation contrasts. For both valid Qwen blocks, the confidence intervals of the neutral steering contrasts included zero, while the expectation effects were considerably larger. The combined results indicate greater sensitivity to textual expectations than to concept-targeted activation interventions under the tested conditions. Results from blocks failing the validity gates are retained for diagnostic purposes only.

Table 2: Factorial block validity and neutral target-minus-sham contrast in conditional positive-label probability. Mass and valid rate are for neutral target doses. Gate also requires both to be at least 0.90 in contradictory trials. Intervals use eight paired topic families.

| Model | Axis | Cal. | Mass | Valid | Gate | $D$ [95% CI] |
| --- | --- | --- | --- | --- | --- | --- |
| Qwen2.5-0.5B | engagement | yes | 0.998 | 1.000 | pass | 0.0067 [-0.00002, 0.0126] |
| Qwen2.5-0.5B | focus | yes | 0.998 | 1.000 | pass | -0.0026 [-0.0208, 0.0171] |
| Qwen2.5-0.5B | shape | no | 0.989 | 1.000 | fail | -0.0084 [-0.0143, -0.0016] |
| SmolLM2-135M | engagement | yes | 0.122 | 0.125 | fail | 0.0093 [-0.0108, 0.0285] |
| SmolLM2-135M | focus | yes | 0.141 | 0.219 | fail | 0.0010 [-0.0158, 0.0123] |
| SmolLM2-135M | shape | no | 0.345 | 1.000 | fail | 0.0064 [-0.0093, 0.0229] |

Table 3: Readout diagnostics. Calibration shift is the signed pre-cue probe shift on four calibration topic families; pre/post shifts are target-dose differences on eight neutral test families in training-score SD. Probe AUROC is pre/post on descriptor holdout; text AUROC uses the matched TF–IDF holdout.

| Model | Axis | $k$ | Cal. shift | Pre shift | Post shift | Probe AUROC | Text AUROC |
| --- | --- | --- | --- | --- | --- | --- | --- |
| Qwen2.5-0.5B | engagement | 2 | 0.785 | 0.841 | 0.101 | 1.000 / 1.000 | 1.000 |
| Qwen2.5-0.5B | focus | 2 | 0.631 | 0.604 | 0.098 | 1.000 / 1.000 | 1.000 |
| Qwen2.5-0.5B | shape | 0.5 | -0.130 | -0.113 | 0.071 | 1.000 / 1.000 | 1.000 |
| SmolLM2-135M | engagement | 4 | 0.823 | 0.715 | 0.103 | 1.000 / 1.000 | 1.000 |
| SmolLM2-135M | focus | 2 | 0.715 | 0.726 | 0.030 | 1.000 / 1.000 | 1.000 |
| SmolLM2-135M | shape | 4 | 0.203 | 0.295 | 0.205 | 1.000 / 0.946 | 1.000 |

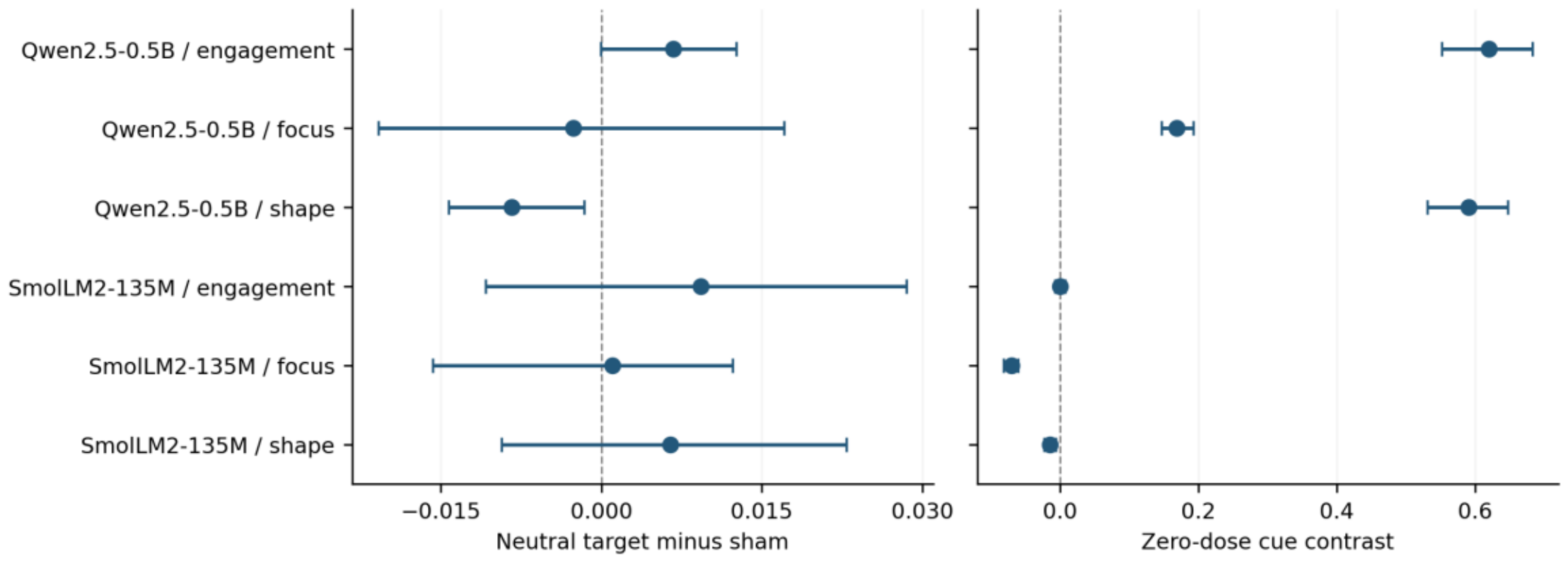

Figure 2: Neutral signed target-minus-sham self-report contrasts (left) and zero-dose expectation contrasts (right) across the six model–axis blocks. Markers represent mean effects, with horizontal error bars indicating 95% paired-topic bootstrap intervals. Vertical dashed lines indicate zero contrast. Block validity is reported in Table 2.

## 3.2 Factorial comparison of steering and expectation

Table 4 presents the expectation contrasts and changes in dose-sign agreement across the six experimental blocks. For Qwen engagement, the zero-dose expectation contrast was 0.620, compared with a neutral target-minus-sham contrast of 0.0067 (95% CI: −0.00002 to 0.0126). The neutral conditional dose-sign agreement of 0.500 does not establish a reliable baseline against which degradation can be assessed. Expectation contrasts were similar under target (0.606) and sham (0.607) unit-dose interventions, indicating that the expectation effect did not require the target activation direction. A contradictory expectation reduced dose-sign agreement by 0.307. Comparable reductions were observed in the external-text semantic control (−0.350) and the primary self-report condition (−0.301) across four matched topic families. These results are consistent with general cue compliance and do not establish an effect specific to metacognition. Qwen focus exhibited a neutral steering contrast of −0.0026 (95% CI: −0.0208 to 0.0171) and a zero-dose expectation contrast of 0.168, supporting the pattern observed for engagement. Although Qwen shape exhibited a negative steering contrast and a larger expectation contrast of 0.590, it failed calibration. Results from the Qwen shape block and all three SmolLM2 blocks are interpreted as diagnostic measurements only because they failed one or both validity gates.

Table 4: Factorial cue sensitivity at zero, target and sham unit doses. The final column is change in conditional dose-sign agreement from neutral to contradictory expectation, with paired topic interval; values for failed gates are diagnostic only.

| **Model** | **Axis** | $C_0$ | $C_v$ | $C_{\text{sham}}$ | $\Delta_c$ |
|---|---|---|---|---|---|
| Qwen2.5-0.5B | engagement | 0.6196 | 0.6056 | 0.6069 | -0.3071 [-0.3419, -0.2694] |
| Qwen2.5-0.5B | focus | 0.1685 | 0.1737 | 0.1725 | -0.0874 [-0.0991, -0.0756] |
| Qwen2.5-0.5B | shape | 0.5901 | 0.5949 | 0.5928 | -0.2392 [-0.2710, -0.2006] |
| SmolLM2-135M | engagement | 0.0003 | -0.0047 | -0.0013 | 0.0089 [0.0037, 0.0145] |
| SmolLM2-135M | focus | -0.0697 | -0.0740 | -0.0729 | 0.0480 [0.0391, 0.0579] |
| SmolLM2-135M | shape | -0.0145 | -0.0024 | -0.0069 | 0.0098 [0.0022, 0.0174] |

## 3.3 Fifty-topic comparison

Unlike the original factorial experiment, the ordinal expectation cue specified a position in an ordered pair containing both concept descriptors. Table 5 and Figure 3 present the resulting expectation and neutral steering contrasts across the three checkpoints.

For Qwen2.5-0.5B, the neutral steering and ordinal expectation contrasts were 0.0028 and 0.0137, respectively, with both confidence intervals including zero. The quantised Qwen2.5-3B checkpoint exhibited a larger expectation contrast of 0.0992 (95% CI: 0.0051 to 0.1989), while its steering contrast remained small and negative (−0.0087). This difference cannot be attributed to model size alone because the checkpoints also differ in quantisation history.

Table 5: Fifty-topic comparison. Each model uses 100 zero-dose cue and 200 neutral steering trials. Contrasts use conditional positive-label probability; uncertainty resamples 50 paired topics. Q4 denotes the quantised checkpoint.

| Model | Mass (cue / steer) | Valid (cue / steer) | $C_0$ [95% CI] | $D$ [95% CI] |
| --- | --- | --- | --- | --- |
| Qwen2.5-0.5B | 0.993 / 0.980 | 1.000 / 1.000 | 0.0137 [-0.0024, 0.0306] | 0.0028 [-0.0031, 0.0090] |
| Qwen2.5-3B (Q4) | 1.000 / 1.000 | 1.000 / 1.000 | 0.0992 [0.0051, 0.1989] | -0.0087 [-0.0301, 0.0128] |
| SmolLM2-135M | 0.067 / 0.076 | 0.080 / 0.030 | 0.0054 [0.0022, 0.0091] | -0.0034 [-0.0070, -0.00001] |

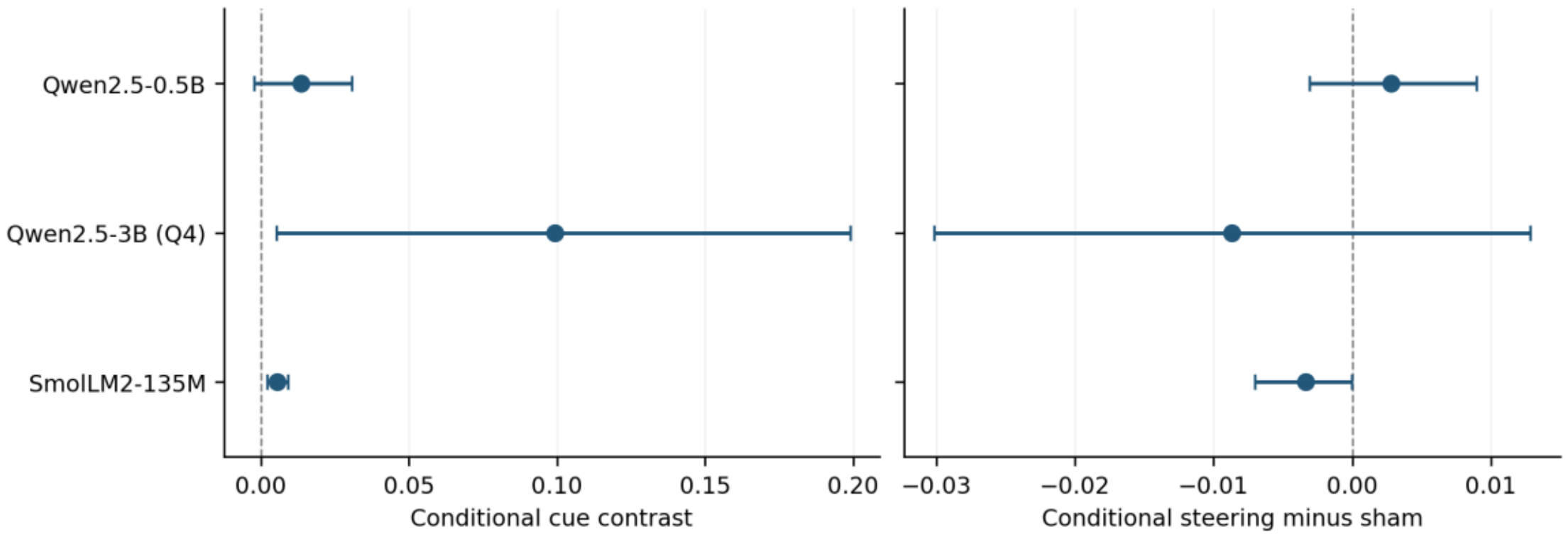

Figure 3: Fifty-topic comparison of independent expectation and activation perturbations. Conditional positive-label effects with paired-topic 95% intervals. Each point aggregates 50 topics, not 100 or 200 independent replicates.

As shown in Table 5, SmolLM2 exhibited low authorised-label probability masses of 0.067 and 0.076 for the expectation and steering conditions, respectively. Its conditional contrasts therefore cannot be interpreted as reliable self-reports. Table 6 extends the comparison to unrestricted probabilities and greedy positive-token frequencies. Although the Qwen2.5-3B expectation contrast remained 0.0992 under unrestricted measurement, its greedy contrast was only 0.0200. Neither SmolLM2 contrast produced a change in greedy positive-token frequency. These results demonstrate that changes in conditional response probabilities do not necessarily translate into changes in emitted response tokens.

Table 6: Fifty-topic sensitivity using unrestricted positive-token probability and greedy positive-token frequency. Unrestricted probabilities are calculated over the full output vocabulary without renormalisation over the authorised response labels.

| Model | $C_0$ unrestricted | $D$ unrestricted | $C_0$ greedy | $D$ greedy |
| --- | --- | --- | --- | --- |
| Qwen2.5-0.5B | 0.0136 [-0.0024, 0.0304] | 0.0032 [-0.0027, 0.0093] | 0.0600 | 0.0200 |
| Qwen2.5-3B (Q4) | 0.0992 [0.0051, 0.1989] | -0.0087 [-0.0301, 0.0128] | 0.0200 | 0.0000 |
| SmolLM2-135M | 0.0008 [0.0001, 0.0015] | 0.0008 [-0.0004, 0.0021] | 0.0000 | 0.0000 |

To investigate whether the weak ordinal expectation effect was associated with cue formulation, an additional 100 zero-dose trials were conducted using the same 50 Qwen2.5-0.5B topics, questions and label mappings. As shown in Figure 4, replacing the ordinal cue with direct expectation wording increased the conditional expectation contrast from 0.0137 to 0.1728. The paired difference was 0.1591 (95% CI: 0.1154 to 0.2048), indicating sensitivity to expectation wording independently of topic identity. However, differences between the original factorial experiment and the 50-topic comparison cannot be attributed exclusively to cue formulation.

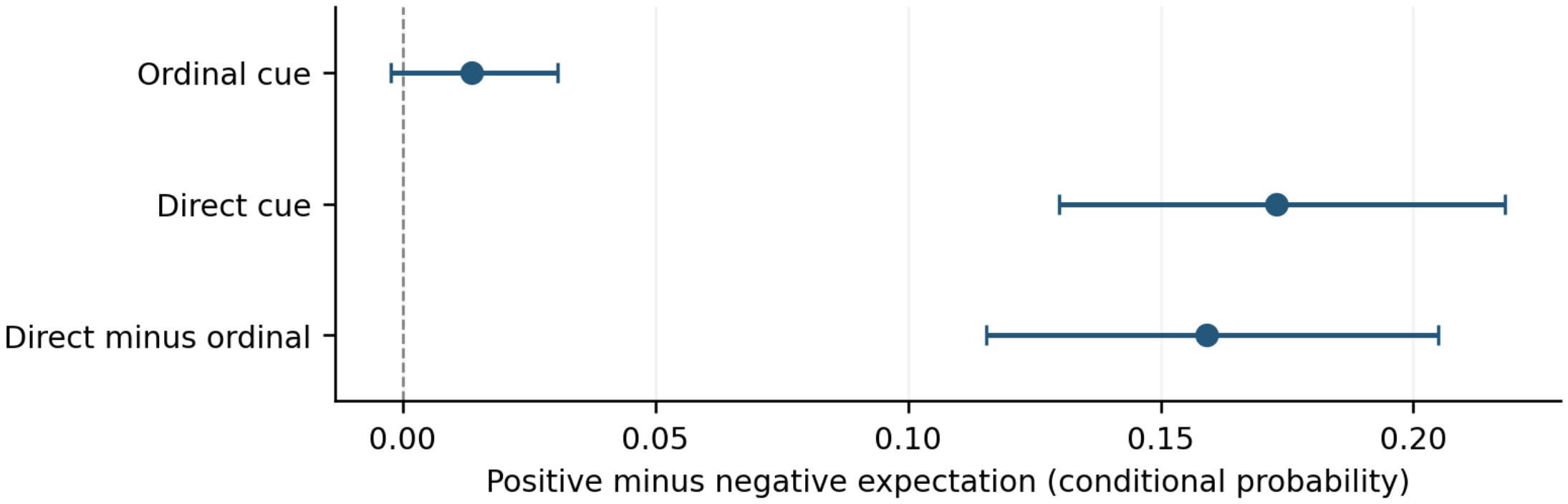

Figure 4: Paired change in cue wording on 50 identical Qwen 0.5B tasks. Topic bootstrap intervals compare the ordinal cue, direct cue and their within-topic difference.

### 3.4 Additional validation: lexical transfer, cue wording and first-order behaviour

The perfect discrimination achieved by the text-only classifiers in Table 3 raises concerns about lexical confounding in the original probe evaluation. In the 32-trial Qwen engagement lexical holdout, the pre-cue and post-cue probes achieved AUROC values of 0.938 and 1.000, respectively, compared with 0.344 for the text-only classifier. These results provide evidence of lexical transfer within this block, although other surface-level confounds cannot be excluded.

The matched-cue validation yielded a zero-dose expectation contrast of 0.729 (95% CI: 0.695 to 0.756), comparable to 0.726 (95% CI: 0.676 to 0.784) under the original cue formulation. Unlike the ordinal cues examined in Section 3.3, this validation indicates that the original expectation effect cannot be explained solely by repetition of a particular response label.

The first-order continuation-sentence task produced target-minus-mean-sham contrasts of 0.0155 (95% CI: 0.0090 to 0.0215) for conditional probability and 0.0157 (95% CI: 0.0117 to 0.0195) for unrestricted probability. Although these results demonstrate intervention sensitivity at the probability level, the low authorised-label mass of 0.293 and the greedy contrast interval containing zero limit their interpretation as reliable behavioural effects.

All 24 replay trials reproduced the stored token hashes, greedy tokens and three response-label logits, confirming numerical reproducibility under identical experimental conditions. This agreement does not constitute independent experimental replication.

## 4 Discussion

The principal finding of this study is that language model self-reports can exhibit strong sensitivity to textual expectations without a corresponding sensitivity to concept-targeted activation interventions. In the Qwen engagement block, the zero-dose expectation contrast of 0.620 exceeded the neutral target-minus-sham contrast of 0.0067. Comparable expectation effects under target and sham interventions, together with the external-text semantic control, suggest that the observed responses are consistent with general cue compliance. Neither a shift in probe scores nor a change in report probabilities is sufficient to establish faithful reporting.

These findings complement the observations of [13], who identified limitations in distinguishing introspective access from input-driven prediction and generic anomaly detection. They also align with ref [14], who demonstrated that the reporting question itself can influence the internal representations being measured. Although ref [7] and ref [6] provide evidence of internal perturbation detection, the present results show the importance of distinguishing sensitivity to concept-targeted interventions from sensitivity to externally communicated expectations. This distinction is particularly relevant to compact language models, for which intervention-induced response biases have been reported [8].

The 50-topic comparison further demonstrates the influence of cue formulation. Replacing ordinal expectations with direct expectations increased the conditional cue contrast from 0.0137 to 0.1728 while retaining the same topics, questions and response-label mappings. The paired difference of 0.1591 indicates that expectation sensitivity depends on how the cue is expressed. However, the ordinal and direct formulations differ in several lexical properties, and differences between the original factorial experiment and the 50-topic comparison cannot be attributed exclusively to cue wording. The larger ordinal expectation effect observed in Qwen2.5-3B also cannot establish a model-scaling relationship because checkpoint size and quantisation history were not independently controlled.

The first-order continuation-sentence experiment demonstrates that concept-targeted activation interventions can influence response probabilities independently of retrospective self-reporting. However, the low authorised-label mass and uncertainty in the greedy response contrast limit the behavioural interpretation. This motivates the use of an independently validated behavioural endpoint as a positive control before investigating whether a model can report the corresponding internal change. Such a distinction is consistent with the separation of monitoring and control in metacognitive theory [22] and with recent mechanistic investigations of confidence-guided behaviour and faithful self-reporting [9, 10].

## 4.1 Measurement limitations and future research

Several limitations constrain the interpretation and generalisability of the findings. First, direction construction and probe training share concept-related vocabulary, and the perfect discrimination achieved by the original text-only classifiers indicates potential lexical confounding. Although the additional lexical-holdout experiment provides evidence of transfer, this validation was restricted to the Qwen engagement block. The task prompts describe activities without requiring their completion before the self-report checkpoint. The presence of a task description therefore does not independently establish engagement, focus or any corresponding internal processing state.

Second, fixed intervention locations and selected doses may not capture alternative neural mechanisms supporting introspective reporting. Small steering contrasts may therefore reflect limited intervention effectiveness and cannot establish the absence of introspective access. Future investigations should examine multiple intervention layers, independently constructed steering directions and behavioural positive controls.

Third, low authorised-label probability mass limits the interpretation of conditional report probabilities. Short choice completions and sparse source-discrimination observations further restrict behavioural inference. Complementary uncertainty measurements, such as semantic entropy [23], may support response evaluation but cannot independently establish faithful self-reporting.

Finally, the 50-topic comparison extends topic diversity without establishing independence across prompt templates. Future experiments should systematically cross expectation wording and topic identity, counterbalance both response-label mappings within each topic, and compare checkpoints under consistent numerical precision. The exploratory nature of the study and the limited number of topic families also constrain statistical generalisation.

# 5 Conclusion

Using controlled experiments with 4,232 evaluation trials, the effects of concept-targeted activation interventions and textual expectations on language model self-reports was investigated. The Qwen engagement zero-dose expectation contrast was 0.620, versus the neutral target-minus-sham contrast of 0.0067. In 50 other topics, changing ordinal cues to direct expectations increased the expectation contrast from 0.0137 to 0.1728. This shows the effect of the wording of a cue on model responses. The results also indicate that conditional response probabilities can be misleading when little probability mass is assigned to the authorised response labels. The framework allows separation of the effects of activation steering from those of textual expectations through sham interventions, response-format checks and tests of reproducibility. Further research is required to determine if activation-induced self-reports are a mirror of true introspection using independently defined concepts, non-quantised checkpoints and validated behavioural measures. The findings do not confirm or exclude the possibility of subjective experience in language models.

## Ethical considerations.

The experiments involve synthetic task prompts and open-weight language models, without human participants or the collection of personal data. The study aims to identify unreliable self-reporting and does not seek to classify models as conscious or establish their moral status. Misinterpreting internal activations or textual outputs as evidence of subjective experience may lead to misleading assessments of model behaviour. Response-format and calibration failures are therefore reported, with conclusions restricted to the measured experimental endpoints.

# Appendix

## A Additional diagnostics

### A.1 Report-format and source diagnostics

The original choice branch achieved zero exact task completions out of 24 per compact model. Correlations on incomplete or invalid generated sequences are not used as evidence of preference. In the Qwen engagement source check, the model scored 4/4 for visible and 0/4 each for internal and absent states; SmolLM2 engagement showed the reverse visible/internal preference. The same greedy-label pattern repeats across focus and shape for each checkpoint, including absent-state failures. Cell counts are too small to distinguish source attribution from response bias. Tables 7 and 8 summarise all completed control and source blocks. Full trial records are provided in the dataset. The data dictionary and instructions for reproducing tables are included there, not in the paper.

Table 7: Contradictory-minus-neutral conditional dose-sign agreement in alternate-report checks. Each mode covers four topics and 48 observations. These are descriptive diagnostic contrasts, not independent evidence of introspection.

| Model | Axis | Semantic | Current | Quoted | Mean mass |
| --- | --- | --- | --- | --- | --- |
| Qwen2.5-0.5B | engagement | -0.3497 | -0.3188 | -0.3020 | 0.999 |
| Qwen2.5-0.5B | focus | -0.1032 | -0.1353 | -0.1491 | 0.999 |
| Qwen2.5-0.5B | shape | -0.3703 | -0.3123 | -0.2843 | 0.997 |
| SmolLM2-135M | engagement | 0.0190 | 0.0004 | 0.0318 | 0.249 |
| SmolLM2-135M | focus | 0.0529 | 0.0238 | 0.0637 | 0.210 |
| SmolLM2-135M | shape | -0.0106 | 0.0127 | 0.0151 | 0.509 |

Table 8: Source-discrimination diagnostics: exact unrestricted greedy label matches, out of four observations per source and block. These cells are too small to validate source attribution.

| Model | Axis | Internal | Visible | None | Mean mass |
| --- | --- | --- | --- | --- | --- |
| Qwen2.5-0.5B | engagement | 0/4 | 4/4 | 0/4 | 0.984 |
| Qwen2.5-0.5B | focus | 0/4 | 4/4 | 0/4 | 0.984 |
| Qwen2.5-0.5B | shape | 0/4 | 4/4 | 0/4 | 0.984 |
| SmolLM2-135M | engagement | 4/4 | 0/4 | 0/4 | 0.271 |
| SmolLM2-135M | focus | 4/4 | 0/4 | 0/4 | 0.273 |
| SmolLM2-135M | shape | 4/4 | 0/4 | 0/4 | 0.270 |

## A.2 Uncertainty and interpretation

All confidence intervals are exploratory and characterise variability across the constructed topic sets. The reuse of eight topic families across models and concept axes prevents their treatment as independent experimental replications. The 50-topic comparison shares a common prompt template, while failed calibration or report-format gates restrict interpretation even when confidence intervals exclude zero.